\pdfoutput=1
\documentclass[10pt,twocolumn,letterpaper]{article}
\usepackage[pagenumbers]{cvpr}
\usepackage{float}
\usepackage{graphicx}
\usepackage{microtype}
\usepackage{needspace}
\usepackage{caption}
\usepackage{amsmath,amssymb}
\usepackage{booktabs}
\usepackage{multirow}
\usepackage{xcolor}
\usepackage{longtable,array}

\newsavebox{\campaigntablebox}
\newcommand{\campaignfit}[1]{\sbox{\campaigntablebox}{\footnotesize #1}%
\ifdim\wd\campaigntablebox>\textwidth
\resizebox{\textwidth}{!}{\usebox{\campaigntablebox}}%
\else\usebox{\campaigntablebox}\fi}

\newcommand{\columnfit}[1]{\sbox{\campaigntablebox}{\footnotesize #1}%
\ifdim\wd\campaigntablebox>\linewidth
\resizebox{\linewidth}{!}{\usebox{\campaigntablebox}}%
\else\usebox{\campaigntablebox}\fi}

\usepackage{placeins}
\newcommand{\experimentfigurewidth}{\textwidth}
\newenvironment{experimentwidefigure}{\begin{figure*}[t]}{\end{figure*}}
\newenvironment{experimentwidetable}{\begin{table*}[t]}{\end{table*}}
\newenvironment{experimenttable}{\begin{table}[t]}{\end{table}}

\renewcommand{\topfraction}{.95}
\renewcommand{\textfraction}{.05}

\newcommand\blfootnote[1]{%
  \begingroup
  \renewcommand\thefootnote{}\footnote{#1}%
  \addtocounter{footnote}{-1}%
  \endgroup
}
\definecolor{cvprblue}{rgb}{0.21,0.49,0.74}
\usepackage[breaklinks,colorlinks,allcolors=cvprblue]{hyperref}
\newcommand{\papertitle}{Beyond Token Counts:\\Efficient Video Encoding Across Tasks}
\newcommand{\authorspace}{\quad}
\newcommand{\gdm}{\textsuperscript{$\star$}}
\newcommand{\ams}{\textsuperscript{$\diamond$}}
\newcommand{\midsize}{\fontsize{9.5}{11.5}\selectfont}
\providecommand{\paperauthors}{
  Michael Dorkenwald\ams\textsuperscript{,1}
  \authorspace
  Guillaume Le Moing\gdm
  \authorspace
  Chris Duvarney\gdm
  \\
  Ignacio Rocco\gdm
  \authorspace
  Daniel Zoran\gdm
  \authorspace
  Mehdi S. M. Sajjadi\gdm
  \vspace{4mm}
  \\
  {\midsize\gdm Google DeepMind} \quad 
  {\midsize\ams University of Amsterdam}
}
\hypersetup{pdftitle={Beyond Token Counts: Efficient Video Encoding Across Tasks},pdfauthor={Michael Dorkenwald, Guillaume Le Moing, Chris Duvarney, Ignacio Rocco, Daniel Zoran, Mehdi S. M. Sajjadi}}

\title{\papertitle}
\author{\paperauthors}
\begin{document}
\raggedbottom
\maketitle
\begin{abstract}
Video encoders devote substantial computation to temporally redundant
observations, but processing fewer tokens changes the features available
to downstream tasks. We study token selection, feature construction,
and readout training using \emph{Selective Deep Processing} (SDP), a
simple baseline that applies deeper encoder layers only to selected
tokens. We evaluate SDP on recognition, depth estimation, tracking,
and mask propagation.
In a jointly pretrained recurrent model, SDP reduces estimated model
FLOPs by 40\%, with a drop of 0.78 percentage points in SSv2 accuracy.
In frozen VideoMAE and V-JEPA encoders, halving the token count reduces
modeled encoder FLOPs by 55\%, with a drop of 0.2 percentage points in SSv2 accuracy when readouts are
trained on retained features alone.
At 75\% token removal, trained attention heads predict full depth maps
from retained features alone, with 9--18\% higher ScanNet depth error
relative to dense encoding. Reusing earlier deep features lowers depth
error for attention heads trained on dense features, but this advantage
over zero filling largely disappears when heads are trained on reduced
features. Trained grid-based linear heads continue to benefit from reuse.
With temporal reuse at the same removal budget, random and feature-change
selection yield similar recognition accuracy. Random selection gives
lower mean depth error with attention heads, while feature-change
selection gives higher DAVIS mask propagation scores.
These findings motivate evaluating token reduction together with feature
construction, readout training, and downstream task requirements.

\end{abstract}
\vspace{-0.2cm}
\section{Introduction}
\begin{experimentwidefigure}
\centering\includegraphics[width=\linewidth]{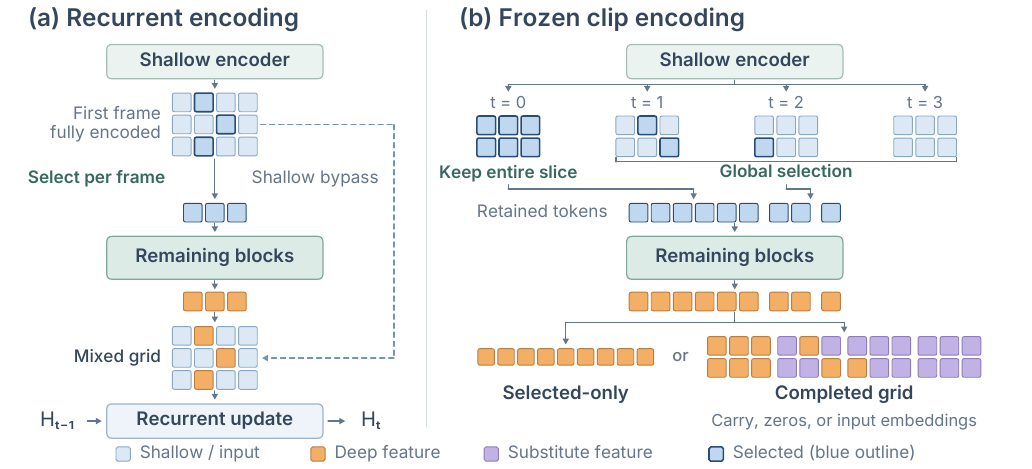}
\caption{\textbf{Selective deep processing in recurrent and frozen video encoders.}
The default selector ranks temporal feature change at corresponding positions.
(a) Each later frame has its own token budget. Deep outputs replace the
corresponding shallow features before the recurrent update. The frame encoder
and recurrent module are jointly pretrained.
(b) The shallow stage supplies positioned input embeddings in the frozen
experiments. All tokens in the initial slice are retained, and later tokens
share one selection budget. The frozen encoder processes the retained tokens and returns the deep features at their original
coordinates or completes the grid with temporal carry, zeros, or calibrated
input embeddings. }
\label{fig:paper-method}
\vspace{-0.2cm}
\end{experimentwidefigure}

\blfootnote{
\textsuperscript{1}Work was done during an internship at Google DeepMind.\\
}

Video representation models provide transferable features for action
recognition~\cite{tong2022videomae,bardes2024vjepa}, scene geometry estimation,
and object tracking~\cite{zoran2026rvm}.
These models tokenize videos into spatial patches or spatiotemporal
tubelets and process them through deep transformer blocks. Static and
rapidly changing regions typically receive the same depth of encoding.
Static or slowly changing content offers opportunities to reduce
computation, but which features can be skipped depends on the downstream
task.

Pruning removes tokens from subsequent blocks~\cite{rao2021dynamicvit,wang2022stts},
merging combines tokens~\cite{tome,vidtldr,kim2024tofu}, and temporal reuse
avoids recomputing some features~\cite{eventful,maskvd,zhu2017dff}.
These methods change which observations are represented and how their features
reach downstream tasks. Depth estimation and tracking depend on spatial and
temporal detail, so their performance may depend on how the reduced
representation preserves that information.

Reducing encoder computation changes the features supplied to the
readout head, which maps them to task predictions. We ask whether skipped
positions need replacement features, which replacements help, and whether
heads trained on dense features can use the reduced representation without
further training. Our objective is to understand how computation allocation,
feature construction, and readout training jointly affect downstream
performance when reducing encoder computation.

To investigate these questions, we use \emph{Selective Deep Processing} (SDP),
a simple baseline that reduces encoder computation by applying deeper
transformer blocks only to selected tokens (\cref{fig:paper-method}).
Selection prioritizes tokens with
greater temporal change. We compare selected outputs alone with grids
completed using substitute features. This separates computation allocation
from the features supplied downstream.

We study two settings. For each dense or reduced Recurrent Video Masked
Autoencoder (RVM)~\cite{zoran2026rvm}, we pretrain the frame encoder and
recurrent module together, then freeze both for downstream evaluation.
For VideoMAE and V-JEPA~\cite{tong2022videomae,bardes2024vjepa}, we use
released clip encoders with fixed weights. We compare readout heads
trained on reduced features with unchanged dense-trained heads. These settings
examine selective processing learned during pretraining and reduction applied
to existing representations, respectively. We evaluate action recognition
on \href{https://www.qualcomm.com/developer/software/something-something-v-2-dataset}{SSv2}~\cite{something},
depth estimation on ScanNet~\cite{scannet},
conditional bounding-box tracking on Waymo~\cite{waymo}, and mask
propagation on DAVIS~\cite{davis2017}.

With readout heads trained on reduced features, SDP retains recognition
accuracy close to dense encoding while substantially reducing computation.
Our depth experiments show that the features needed after reduction depend
on the readout. Attention heads predict full depth maps from retained
encoder features alone. At 75\% token removal, grid-based linear heads
benefit from filling skipped positions with earlier deep features, while
calibrated input embeddings offer no improvement over zeros. Training
attention readout heads on reduced features largely removes the depth
advantage of temporal carry over zeros, whereas grid-based linear heads
continue to benefit from carry.

\begin{itemize}
\item \textbf{Efficient encoding across model architectures.}
We introduce SDP, which reduces approximate RVM
model FLOPs by 40\% and modeled frozen-encoder FLOPs by 55\%, with trained
readout heads keeping recognition losses below one percentage point.
\item \textbf{Readout training recovers performance after pruning.}
On both frozen encoders, attention heads trained on reduced features with
temporal carry improve recognition and depth estimation over dense-trained
heads given exactly the same features.

\item \textbf{Token choice matters more for DAVIS mask propagation.}
At 75\% removal on both frozen encoders, random and feature-change selection
yield nearly identical recognition accuracy. Selecting tokens by feature
change gives higher DAVIS mask propagation scores.
\end{itemize}

\section{Related Work}
\paragraph{Video representation learning.}
Video transformers use attention to model spatial and temporal
relationships~\cite{arnab2021vivit,bertasius2021timesformer}. Masked pretraining
predicts pixels~\cite{tong2022videomae,wang2023videomaev2,omnimae}, discrete
tokens~\cite{bevt}, or feature-derived targets~\cite{maskfeat,bardes2024vjepa,salehi2024sigma}.
Teacher-guided learning~\cite{umt} and general-purpose
encoders~\cite{videoprism,wang2024internvideo2} extend transfer across tasks.
We use VideoMAE and V-JEPA to test frozen encoders pretrained by pixel
reconstruction and feature prediction, respectively. RVM~\cite{zoran2026rvm}
learns recurrent integration through asymmetric masked reconstruction,
allowing us to train selective encoding together with the recurrent module.

\paragraph{Selective computation and token reduction.}
Pruning and token reorganization~\cite{rao2021dynamicvit,ats,liang2022evit,patchslimming},
adaptive depth~\cite{yin2022avit}, and merging~\cite{tome,kim2024tofu} reduce
transformer computation. DiffRate~\cite{diffrate} learns layer-specific
pruning and merging rates. Video approaches include spatiotemporal
selection~\cite{wang2022stts,chen2023evad}, merging~\cite{vidtldr,tempme},
repeated-patch compression~\cite{rlt}, and training from partial
observations~\cite{qing2024mar,everest}. Comparative
studies~\cite{haurum2023whichtokens,pollard2025videomerge} and
LITE~\cite{hao2025lite} motivate simple controls, including random selection.
Our experiments compare simple allocation policies and examine how
downstream readout heads use the resulting features.

\paragraph{Spatial coverage and feature recovery.}
Several methods preserve or recover a spatial feature grid while processing
fewer tokens through expensive layers.
Evo-ViT~\cite{xu2022evovit} updates informative and placeholder tokens
at different rates; LookupViT~\cite{koner2024lookupvit} exchanges information
between compact and high-resolution representations. TokenLearner's
TokenFuser~\cite{tokenlearner} maps learned tokens back to a spatial grid.
Token completion~\cite{zhou2023tokensparsification} and SViT~\cite{svit}
retain early or pruned features, while Token Cropr~\cite{cropr} reinserts
tokens through Last Layer Fusion. We compare selected features with several
completed grids across video tasks. Holding the selected deep outputs fixed
lets us measure how completion and readout training affect prediction.

\paragraph{Temporal feature reuse.}
Reusing features across frames reduces repeated processing of similar
content. Deep Feature Flow~\cite{zhu2017dff} uses motion compensation;
Eventful Transformers~\cite{eventful} selectively update buffered
computation; MaskVD~\cite{maskvd} reuses features for detection.
Temporal Cluster Assignment~\cite{yung2025tca} refines clustered features
for segmentation, and ResidualViT~\cite{residualvit} combines temporal
residual encoding with distillation. Our frozen-encoder carry copies an
earlier deep output to the same spatial coordinate after non-causal clip
encoding. It completes the encoder output rather than caching intermediate
computation. The recurrent variant instead supplies current shallow
observations before temporal integration.

\section{Method}
\label{sec:paper-method}
SDP reduces encoder computation by applying the deeper transformer blocks
only to selected tokens (\cref{fig:paper-method}). Downstream modules receive
either the selected deep features alone or a complete grid with substitute
features at skipped positions. This separates the allocation of deep computation from the
features available for prediction. We call features at the selection point
\emph{shallow} and outputs of the remaining blocks \emph{deep}.

\subsection{Selective deep encoding}
Let $X\in\mathbb R^{N\times D}$ contain the $N$ tokens of a frame or clip
after patch or tubelet projection and positional encoding, with $D$ features
per token. We denote the composition of encoder blocks $a$ through $b$
by $F_{a:b}$.
Splitting an $L$-block encoder after block $k$ gives
\begin{equation}
S=F_{1:k}(X),\qquad
Z_{\mathcal I}=F_{k+1:L}(S_{\mathcal I}),
\label{eq:paper-shared-encoding}
\end{equation}
where $\mathcal I$ indexes the $K$ retained positions, and $S_{\mathcal I}$
contains the corresponding rows of $S$. All tokens pass through the first
$k$ blocks; only selected tokens pass through the remaining blocks.
At $k=0$, shallow features are the input embeddings, $S=X$.
Selected tokens retain positional information but attend to fewer tokens,
so their outputs can differ from dense encoding.

We retain all tokens in the first recurrent frame or initial clip slice for
deep encoding, providing an initial deep observation at every spatial
coordinate. In clip encoders, initial-slice tokens attend over the reduced
clip sequence. For later observations,
our default selector ranks tokens by cosine distance between features at
corresponding positions in consecutive observations:
\begin{equation}
s_{t,p}=1-\frac{\langle f_{t,p},f_{t-1,p}\rangle}
{\|f_{t,p}\|_2\,\|f_{t-1,p}\|_2},\quad t>0,
\label{eq:paper-score}
\end{equation}
where $f_{t,p}$ is the selection feature at spatial position $p$ in frame
$t$ for RVM or temporal slice $t$ for frozen clip encoders; the initial
observation has index $t=0$.
We retain the highest-scoring tokens within the budget. The score measures
embedding change, which may arise from camera motion, object motion, or
appearance changes; it does not estimate optical flow.
In the frozen setting, the score also depends on positional embeddings.

\subsection{Features supplied downstream}
\label{sec:paper-output-method}
\emph{Selected-only} output consists of $Z_{\mathcal I}$ with its retained
positional information. Alternatively, we assemble a complete feature grid:
\begin{equation}
\widetilde z_i=\begin{cases}
z_i,&i\in\mathcal I,\\
v_i,&i\notin\mathcal I.
\end{cases}
\label{eq:paper-grid-assembly}
\end{equation}
Here, $i$ indexes positions in the original token grid. The substitute
$v_i$ fills a skipped position without deep encoding.

\begin{center}\footnotesize\setlength{\tabcolsep}{3pt}
\begin{tabular}{@{}lp{5.5cm}@{}}
\toprule
Output & Information supplied\\
\midrule
Selected-only & Retained deep features; no completed grid\\
Temporal carry & Latest retained deep output at the same coordinate\\
Zero & Zero vector before task-specific preprocessing\\
Shallow & Current early features, normalized or calibrated\\
\bottomrule
\end{tabular}
\end{center}

In the frozen-encoder setting, temporal carry supplies the most recent
retained deep feature at the same spatial coordinate:
\begin{equation}
\begin{aligned}
r(t,p)&=\max\{\nu\le t:(\nu,p)\in\mathcal I\},\\
v_{t,p}&=z_{r(t,p),p}.
\end{aligned}
\label{eq:paper-carry}
\end{equation}
Retaining the initial slice guarantees a source feature at every coordinate,
so $r(t,p)$ always exists. Carry resets at each encoder-chunk boundary and
uses no motion compensation. The attention depth readout can predict a
full map without completing the encoder grid.

\subsection{Jointly trained recurrent encoding}
We evaluate SDP in Recurrent Video Masked Autoencoders
(RVM)~\cite{zoran2026rvm}, which encode frames and update a learned
temporal state. We retain the recurrent architecture and modify the frame
encoder. At frame $t$, all tokens pass through the first $k$ encoder blocks
to produce $S_t$.
Selected tokens continue through the encoder, and their deep outputs replace
the corresponding entries in the layer-normalized shallow grid.
The resulting \emph{SDP with shallow features} representation $U_t$ uses
$v_{t,p}=\operatorname{LN}(S_{t,p})$ at skipped positions and enters
recurrence:
\begin{equation}
H_t=\mathcal R_\psi(H_{t-1},U_t).
\label{eq:paper-rvm-state}
\end{equation}
Here, $H_t$ is the recurrent state and $\mathcal R_\psi$ is the recurrent
module with learned parameters $\psi$.
Selection uses $f_{t,p}=S_{t,p}$, with the same retained fraction allocated
separately within each later frame. Thus, every position still supplies a
current observation to recurrence, including positions that skip deep encoding.

For each recurrent variant of SDP, we jointly pretrain the frame encoder and recurrent module from scratch
so recurrence learns with the shallow and deep features used at evaluation.
Uniformly shallow models and SDP without shallow features are evaluated in
\cref{sec:paper-rvm-compact}.

\subsection{Post-hoc reduction of frozen clip encoders}
\label{sec:paper-selection-method}
A frozen encoder processes a clip with $T$ temporal slices and $P$ spatial
positions per slice, giving $N=TP$ tokens. We select tokens from positioned
embeddings $f_{t,p}=x_{t,p}$ before the first block ($k=0$), so all 24
encoder blocks process only the retained tokens. We keep all $P$ tokens
from the first temporal slice,
$\mathcal I_0=\{(0,p):1\le p\le P\}$. For removal fraction $q$, the total
retained count $K$, including the initial slice, is
\begin{equation}
K=\max\{P,\min\{N,\lfloor(1-q)N+\tfrac12\rfloor\}\},
\label{eq:paper-budget}
\end{equation}
\begin{equation}
\mathcal I=\mathcal I_0\cup\operatorname{Top}_{K-P}\{s_{t,p}:t>0\}.
\label{eq:paper-retained}
\end{equation}
The Top operator returns the indices of the $K-P$ highest-scoring tokens
across all later slices, so different slices may retain different fractions.
The recurrent setting instead assigns a separate budget to each later frame.
With eight slices, 87.5\%
removal leaves only the initial slice.

Retained tokens attend to retained tokens from both earlier and later slices.
After this non-causal encoding, we pass their outputs directly to the readout
head or use them to complete the feature grid.

For shallow completion, we shift and scale each shallow-feature channel to
match the mean and standard deviation of the normalized retained deep
features. We compute these statistics over each evaluation batch and use the
adjusted features at skipped positions. This adds no learned parameters.
At $k=0$, the shallow features are the input embeddings.
Supplementary Section A specifies calibration,
normalization, and task-specific resizing.

\section{Experiments}
\label{sec:paper-experiments}
We investigate selective deep processing during recurrent representation
learning and in pretrained clip encoders, then examine how feature
construction, readout training, and token selection affect downstream performance.

\subsection{Experimental Setup}
\noindent\textbf{Recurrent models.}
For each RVM configuration~\cite{zoran2026rvm}, including the dense baseline,
we jointly pretrain the frame encoder and recurrent module from scratch. All
configurations use the same pretraining objective, dataset, and schedule,
with 250 million training samples drawn from 2.5 million YouTube videos.
The reconstruction targets are features from DINOv2 ViT-B~\cite{oquab2024dinov2}.

\noindent\textbf{Frozen clip encoders.}
For VideoMAE-v1~\cite{tong2022videomae} and V-JEPA~\cite{bardes2024vjepa},
we use released ViT-L checkpoints (24 blocks, width 1,024). Encoder weights
remain fixed throughout the frozen-encoder experiments.

\begin{center}\footnotesize\setlength{\tabcolsep}{3pt}
\begin{tabular}{@{}>{\raggedright\arraybackslash}p{1.65cm}>{\raggedright\arraybackslash}p{2.70cm}>{\raggedright\arraybackslash}p{3.25cm}@{}}
\toprule
Property & Recurrent (RVM-based) & Frozen clips\\
\midrule
Backbone & ViT-B/16 & VideoMAE / V-JEPA ViT-L\\
Training & Joint pretraining & Encoder weights fixed\\
Split $k$ & 2 & 0\\
Budget & Per later frame & Global clip; initial anchor\\
Integration & Learned recurrence & Non-causal clip attention\\
Output & Shallow/deep assembly & Selected-only or completion\\
\bottomrule
\end{tabular}
\end{center}

\begin{experimentwidetable}
\centering\footnotesize\setlength{\tabcolsep}{4pt}
\begin{tabular*}{\textwidth}{@{\extracolsep{\fill}}lrrrrr@{}}
\toprule
Configuration & Model & SSv2 & ScanNet & Waymo & DAVIS\\
 & GFLOPs $\downarrow$ & Acc. (\%) $\uparrow$ & AbsRel $\downarrow$ & IoU (\%) $\uparrow$ & J\&F (\%) $\uparrow$\\
\midrule
Dense & 68.63 & 60.00 & 0.1024 & 67.91 & 62.96\\
Shallow, $k=4$ & 39.90 & 58.46 & 0.1029 & 66.58 & 61.67\\
SDP w/o shallow, $k=2$, 75\% & 27.34 & 57.37 & 0.1151 & \textemdash & 46.17\\
\textbf{SDP w/ shallow, $k=2$, 75\%} & 41.34 & 59.22 & 0.1052 & 67.36 & 64.07\\
SDP w/ shallow (random), $k=2$, 75\% & 41.34 & 59.00 & 0.1061 & 65.93 & 59.51\\
\bottomrule
\end{tabular*}

\caption{\textbf{Selective processing and architectural baselines in recurrent video models.}
Selective configurations exclude 75\% of tokens in each later frame from
deep encoding. Shallow $k=4$ and SDP with shallow features have comparable
model FLOPs. All configurations are independently pretrained from scratch
with the same objective, data, and schedule. Model GFLOPs per sequence are
approximate. Supervised readouts are trained separately for each representation;
DAVIS uses mask propagation. Scores are individual evaluations; a dash denotes
an unreported score.}
\label{tab:paper-rvm-architecture}
\vspace{-0.2cm}
\end{experimentwidetable}

\noindent\textbf{Tasks and metrics.}
We evaluate four complementary properties of video representations:
action recognition (SSv2~\cite{something}, top-1 accuracy), depth prediction
(ScanNet~\cite{scannet}, absolute relative depth error, AbsRel), object
tracking (Waymo~\cite{waymo}, bounding-box IoU conditioned on the initial
box), and feature correspondence (DAVIS-2017~\cite{davis2017}, mask
propagation J\&F). Accuracy, IoU, and J\&F are reported as percentages.
For frozen encoders, SSv2, ScanNet, and Waymo use 16-frame $224\times224$
clips (1,568 tokens), while DAVIS uses 16-frame $480\times880$ chunks
(13,200 tokens). Frozen-encoder tracking uses non-causal clip features.

\noindent\textbf{Readout heads.}
Following the evaluation framework of \citet{zoran2026rvm}, we freeze the
pretrained encoder and, for RVM, the recurrent module. In our experiments,
we train supervised readouts for 40,000 steps. We use attention readouts for
recognition, depth, and tracking, and additionally evaluate pooled linear
recognition and grid-based linear depth. DAVIS uses non-parametric mask
propagation. Unless stated otherwise, each supervised readout is trained
from random initialization on features constructed in the same manner as
at evaluation (\emph{adapted} readout).
\Cref{sec:paper-compatibility} compares these readouts with unchanged
readouts trained on dense features. Supplementary Section A specifies
architectures, training, and preprocessing.

\noindent\textbf{Token budgets.}
For recurrent models, removal applies to each later frame. For frozen
encoders, removal ratios of 25, 50, 67.5, 75, and 87.5\% refer to the full
clip, including the fully retained initial slice. These ratios describe
tokens skipping deep encoding, not FLOP reductions.

\noindent\textbf{Computation accounting.}
For frozen encoders, we report modeled encoder FLOPs, including embedding
and transformer blocks but excluding selection, feature completion,
normalization, and readouts. For recurrent models, we report approximate
model FLOPs per sequence, including recurrent computation. Supplementary
Section B details the estimates and ToMe accounting. These costs do not
measure end-to-end latency or memory consumption.

\noindent\textbf{Reporting.}
Results are individual evaluations unless repetitions are explicitly
reported. Repeated results give the mean and sample standard deviation.
Supplementary Sections A--D provide implementation details and additional
results.

\subsection{Selective Depth in Recurrent Models}
\label{sec:paper-rvm-compact}
We compare selective deep processing with processing all tokens through a
shallower encoder. \Cref{tab:paper-rvm-architecture} compares dense and uniformly
shallow encoding with SDP variants. Both SDP variants fully encode the first
frame; in each later frame, all tokens receive two encoder blocks and 25\%
continue through the remaining blocks.

\noindent\textbf{Comparison with dense encoding.}
SDP with shallow features reduces approximate model computation from 68.63 to
41.34 GFLOPs per sequence (39.8\%) while retaining a recurrent update at every
position. SSv2 accuracy decreases from 60.00\% to 59.22\%, while DAVIS J\&F
increases from 62.96 to 64.07. Depth error increases slightly and tracking IoU
decreases slightly.

\noindent\textbf{Selective versus uniformly shallow encoding.}
A four-block encoder processes all positions uniformly and requires 39.90
model GFLOPs, including recurrence. SDP with shallow features uses 3.6\%
more computation but achieves 0.76 percentage points higher SSv2 accuracy
and 2.40 points higher DAVIS J\&F. Conversely, uniformly shallow encoding
achieves lower depth error (0.1029 versus 0.1052 AbsRel). At comparable
model costs, these two allocations therefore exhibit different task
trade-offs.

\noindent\textbf{Recurrent update coverage.}
Without shallow features, SDP supplies only selected deep outputs and skips
unselected positions within recurrence. With shallow features, every position
supplies a current observation and receives a recurrent update. The latter
configuration achieves 64.07 rather than 46.17 DAVIS J\&F, at an approximate
cost of 41.34 rather than 27.34 GFLOPs. This 17.90-point difference reflects
the combined effects of feature construction, recurrent update coverage,
and additional computation.

At the same budget with shallow features, feature-change and random selection
achieve similar SSv2 accuracy (59.22\% and 59.00\%), but feature-change
selection achieves 4.56 points higher DAVIS J\&F. We examine this task
dependence further with fixed pretrained clip encoders.

\begin{experimentwidefigure}
\centering
\includegraphics[width=\experimentfigurewidth]{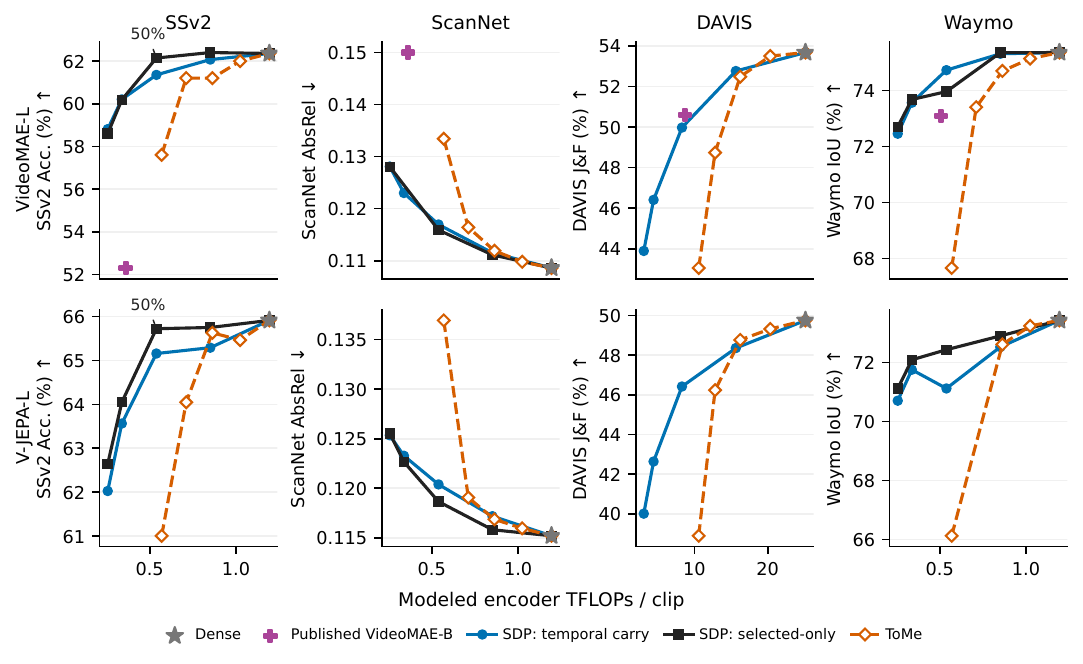}
\caption{\textbf{Token reduction in frozen VideoMAE and V-JEPA encoders.}
Performance versus modeled encoder FLOPs across four tasks and 25--75\%
token removal. SDP with temporal carry (blue) and selected-only output (black)
is compared with dense encoding, ToMe, and published VideoMAE-B references~\cite{zoran2026rvm}.
Rows show VideoMAE-L and V-JEPA-L.}
\label{fig:paper-tradeoff}
\vspace{-0.2cm}
\end{experimentwidefigure}

\subsection{Token Reduction in Frozen Encoders}
We next apply SDP to pretrained clip encoders with fixed weights.
At 50\% token removal, selected-only SDP reduces modeled encoder FLOPs by
54.9\% at $224\times224$, while SSv2 accuracy decreases by only 0.21 and
0.19 percentage points on VideoMAE-L and V-JEPA-L, respectively.
\Cref{fig:paper-tradeoff} compares downstream performance against modeled
encoder FLOPs across token-removal ratios, tasks, and both backbones,
including temporal-carry and selected-only SDP, ToMe, and published
smaller-encoder references.

\noindent\textbf{Selected-only versus temporal carry.}
Selected-only output is competitive with temporal carry and often gives
slightly higher recognition accuracy and lower depth error, while tracking
results are mixed. At 50\% removal, SSv2 accuracy is 62.15\% versus 61.35\%
on VideoMAE and 65.72\% versus 65.16\% on V-JEPA. ScanNet AbsRel is also
lower with selected-only output: 0.1159 versus 0.1169 and 0.1187 versus
0.1204, respectively. Temporal carry improves VideoMAE tracking by 0.77 IoU
points but reduces V-JEPA tracking by 1.31 points. Both constructions require
538.9 modeled encoder GFLOPs per $224\times224$ clip.
Of these two constructions, only temporal carry supports the
evaluated DAVIS pipeline, which requires a full feature grid. Completion
therefore provides interface compatibility without consistently improving
performance on tasks that accept retained features directly.

\noindent\textbf{Comparison with token merging.}
At comparable modeled encoder costs, selected-only SDP at 50\% removal
outperforms the evaluated ToMe $r=64$ configuration by approximately 4.5 and
4.7 SSv2 percentage points on VideoMAE and V-JEPA, respectively (538.9 versus
569.4 GFLOPs). For $224\times224$ inputs, SDP processes 784 tokens throughout
the encoder, whereas the evaluated ToMe schedule targets 64 merges per block
and ends with 56 tokens before unmerging. These configurations differ in how
they allocate computation across layers and construct downstream features.

\noindent\textbf{Comparison with a smaller encoder.}
Token reduction also provides an alternative to reducing encoder capacity.
With temporal carry at 67.5\% removal, VideoMAE-L achieves higher SSv2
accuracy than the published dense VideoMAE-B baseline~\cite{zoran2026rvm}
(60.21\% versus 52.30\%) and 18\% lower ScanNet depth error
(0.123 versus 0.150 AbsRel). Modeled encoder costs are 338.5 and 360.7 GFLOPs per clip, respectively.
On Waymo, 67.5\% removal gives 73.56 mIoU versus 73.1 for dense
VideoMAE-B at one-third fewer modeled encoder FLOPs. On DAVIS, 50\%
removal gives a similar score at comparable cost.

\begin{experimentwidefigure}
\centering
\includegraphics[width=\experimentfigurewidth]{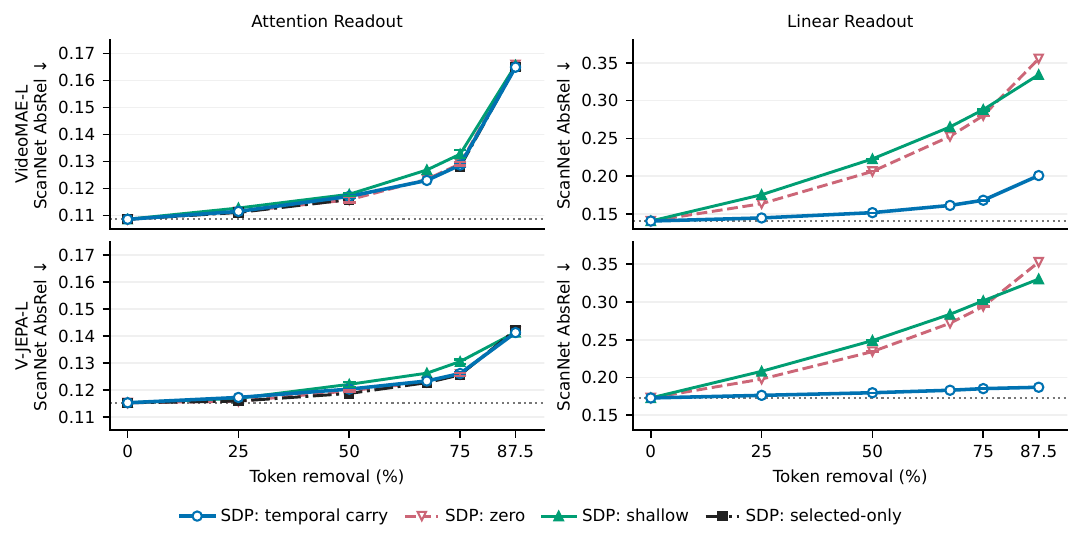}
\caption{\textbf{Feature completion is not uniformly beneficial.}
Trained attention readout heads perform similarly with retained features alone
or temporal carry (left). Grid-based linear readout heads require a grid and
benefit from carry over zeros (right). At 75\% removal, carry and zero
attention-depth means differ by less than 0.0005 AbsRel, whereas carry lowers
mean linear depth error by 37--40\%. Calibrated input embeddings give higher
mean error than zeros at this budget in both pipelines.}
\label{fig:paper-readouts}
\medskip
{\footnotesize\setlength{\tabcolsep}{7pt}
\begin{tabular}{@{}lrrrrr@{}}
\toprule
Readout head & Dense & Selected-only & Carry & Zero & Shallow\\
\midrule
\multicolumn{6}{@{}l}{\textbf{VideoMAE-L}}\\
Attention & 0.1086 & $0.1281$ & $0.1287\pm0.0006$ & $0.1291\pm0.0006$ & $0.1327\pm0.0014$\\
Linear & 0.1405 & \textsc{n/a} & $0.1681\pm0.0005$ & $0.2801\pm0.0001$ & $0.2880\pm0.0011$\\
\midrule
\multicolumn{6}{@{}l}{\textbf{V-JEPA-L}}\\
Attention & 0.1152 & $0.1255$ & $0.1261\pm0.0006$ & $0.1258\pm0.0006$ & $0.1305\pm0.0007$\\
Linear & 0.1728 & \textsc{n/a} & $0.1852\pm0.0004$ & $0.2940\pm0.0003$ & $0.3014\pm0.0010$\\
\bottomrule
\end{tabular}
}
\captionof{table}{\textbf{ScanNet depth at 75\% token removal.}
Carry and zero give similar mean attention-depth errors, while carry
substantially improves grid-based linear depth. Shallow completion gives
higher mean error than zeros in both pipelines. Readouts are trained on their
respective input representations. Dense and selected-only results are individual
evaluations; carry, zero, and shallow report the mean $\pm$ sample SD over
three independently trained readouts. Lower AbsRel is better. N/A denotes an
unsupported input to the grid-based linear readout.}
\label{tab:paper-depth}
\vspace{-0.2cm}
\end{experimentwidefigure}

\noindent\textbf{Performance across tasks.}
Task sensitivity also differs relative to dense encoding. At 50\% removal
with temporal carry, recognition loses 1.01 and 0.75 percentage points on
VideoMAE and V-JEPA, while depth error increases by 7.7\% and 4.5\%, tracking
loses 0.62 and 2.31 IoU points, and DAVIS loses 3.70 and 3.33 J\&F points.
DAVIS uses a larger input resolution, with 66.9\% fewer modeled encoder FLOPs.
At 87.5\% removal, only the initial slice receives deep encoding and
recognition deteriorates sharply (Supplementary Section C).

\begin{experimentwidefigure}
\centering
\includegraphics[width=\experimentfigurewidth]{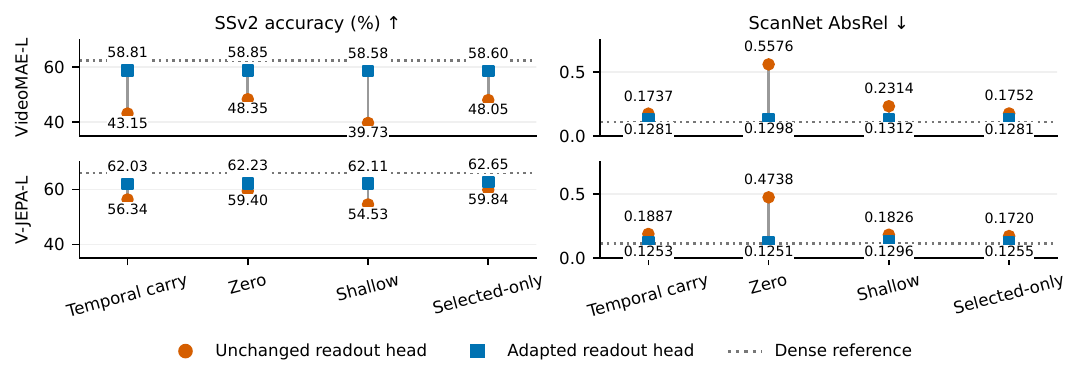}
\caption{\textbf{Readout adaptation across feature constructions at 75\% removal.}
Orange circles show unchanged dense-trained attention readout heads; blue
squares show heads trained on each feature construction. Each pair receives
identical encoder features. Dotted lines denote dense references; points
are individual evaluations.}
\label{fig:paper-adaptation}
\vspace{-0.2cm}
\end{experimentwidefigure}

\subsection{Downstream Feature Construction}
\label{sec:paper-availability}
We compare predicting from retained encoder features alone with filling
skipped positions before prediction. We hold the retained encoder outputs fixed.
For supervised tasks, we train a separate readout head on each supported
representation using the same recipe within each architecture. DAVIS uses
non-parametric mask propagation. Depth results for completed grids at 50\%
and 75\% removal average three independently trained heads, and error bars
show sample standard deviations.

\noindent\textbf{Depth from retained features.}
Attention readout heads predict full depth maps from 392 of 1,568 encoder tokens
at 75\% removal, reducing modeled encoder FLOPs by 78.5\% at $224\times224$.
AbsRel increases from 0.1086 to 0.1281 on VideoMAE and from 0.1152 to 0.1255
on V-JEPA, 18\% and 9\% above dense encoding (\cref{tab:paper-depth}).
The retained set includes all 196 initial-slice positions and one seventh
of later-slice tokens, providing full initial spatial coverage.

\noindent\textbf{When completion helps.}
For trained attention readout heads, temporal carry offers little benefit
over retained features alone (\cref{fig:paper-readouts,tab:paper-depth}).
At 75\% removal, carry and zero mean errors also differ by less than
0.0005 AbsRel. Grid-based linear readout heads require a complete grid;
here, carry reduces mean error over zeros by 40\% on VideoMAE and 37\% on
V-JEPA. Calibrated input embeddings give higher mean error than zeros in
both pipelines. All three fills provide a complete grid, but only temporal carry improves
linear depth prediction over zeros. For trained attention heads, carry and
zeros yield nearly identical mean errors. The two readout pipelines also
differ in capacity and preprocessing. ScanNet mainly captures camera motion through static scenes~\cite{scannet},
so the depth benefit of carry for moving objects remains untested.

\noindent\textbf{Recognition and mask propagation.}
At 75\% removal, pooled linear heads classify directly from retained features,
with SSv2 accuracy within 0.5 percentage points of their dense baselines on
both encoders.
Conversely, DAVIS propagation
requires a grid: carry improves over zeros by 10.36 and 9.46 J\&F points,
respectively. Completion can thus be omitted for the evaluated attention
and pooled linear readout heads, while temporal carry provides useful
substitutes for grid-based depth and mask propagation. Both remain less
accurate with carry than with dense encoding.

\subsection{Readout Adaptation and Compatibility}
\label{sec:paper-compatibility}
Dense-trained attention readout heads can be reused, but training new heads
on the same reduced features substantially improves recognition and depth
prediction.

\noindent\textbf{Attention readout heads.}
With unchanged dense-trained heads, temporal carry gives substantially lower
depth error than zeros. At 75\% removal on VideoMAE, AbsRel is 0.1737 with
carry and 0.5576 with zeros. We then train a new head from random
initialization for each feature construction, keeping encoder outputs fixed.
Errors fall to 0.1281 and 0.1298, respectively: training largely removes the
advantage of carry over zeros (\cref{fig:paper-adaptation}).

\noindent\textbf{Linear readout heads.}
The same comparison gives a different result for grid-based linear depth.
Unchanged heads give 0.2087 AbsRel with carry and 0.3478 with zeros;
newly trained heads give 0.1683 and 0.2801. Both improve, but carry retains
a substantial advantage. V-JEPA shows the same attention-versus-linear
pattern (individual evaluations, Supplementary Section D).
After readout training, temporal carry still improves linear depth prediction over zero filling, while the two fills yield similar errors for attention heads.

\noindent\textbf{Reusing dense-trained weights.}
Training readout heads also improves recognition without changing the encoder
outputs. At 75\% removal with carry, accuracy increases from 43.15\% to
58.81\% on VideoMAE and from 56.34\% to 62.03\% on V-JEPA. Because both heads receive identical features, these gains show how much SSv2 accuracy can be recovered by training the readout alone.

\subsection{Token Selection Across Tasks}
\label{sec:paper-selector-results}
\Cref{tab:paper-selection} compares random, feature-change, and pixel-change
selection at 75\% token removal. All three use temporal carry and, for
each supervised task, the same readout training procedure.

\begin{experimenttable}
\centering\footnotesize\setlength{\tabcolsep}{3pt}
\begin{tabular}{@{}lrrr@{}}
\toprule
Selection & SSv2 & ScanNet & DAVIS\\
 & Acc. (\%) $\uparrow$ & AbsRel $\downarrow$ & J\&F (\%) $\uparrow$\\
\midrule
\multicolumn{4}{l}{\textit{VideoMAE-L}}\\
Random & 58.33 & 0.1244 & 38.65\\
Feature change & 58.41 & 0.1287 & 43.89\\
Pixel change & 58.24 & 0.1296 & 44.25\\
\multicolumn{4}{l}{\textit{V-JEPA-L}}\\
Random & 62.10 & 0.1241 & 38.14\\
Feature change & 62.01 & 0.1261 & 40.01\\
Pixel change & 62.46 & 0.1261 & 40.60\\
\bottomrule
\end{tabular}

\caption{\textbf{Token selection at 75\% removal.}
All selectors use temporal carry.
Random-selection results and feature-change results on SSv2 and ScanNet
are three-run means; other scores are individual evaluations.
Supplementary Section C.4 reports standard deviations and the repetition protocol.}
\label{tab:paper-selection}
\vspace{-0.3cm}
\end{experimenttable}

\noindent\textbf{Depth and mask propagation favor different selectors.}
Mean SSv2 accuracy differs by less than 0.1 percentage point between random
and feature-change selection across three runs on both encoders. Random
selection gives lower mean attention-depth error, by 3.3\% on VideoMAE and
1.6\% on V-JEPA. Feature-change selection scores 5.24 and 1.87 points
higher on DAVIS, respectively. Pixel change gives the highest observed
DAVIS scores.

\section{Conclusion}
Selective Deep Processing reduces computation while keeping recognition
and tracking performance close to dense baselines. We estimate a 40\%
reduction in model FLOPs for the recurrent model and a 55\% reduction in
encoder FLOPs for frozen VideoMAE-L and V-JEPA-L. On both frozen encoders,
training new readout heads on the reduced features improves recognition
and depth prediction over reusing the original heads on the same inputs.
The value of reusing earlier features depends on how the readout uses
them. Attention heads can predict full depth maps directly from retained
features, while grid-based depth heads and mask propagation benefit from
filling skipped positions with earlier features. At 75\% token removal,
random and feature-change selection yield nearly identical recognition
accuracy on both frozen encoders. Yet random selection gives lower ScanNet
depth error, while feature-change selection better preserves object masks
across frames on DAVIS.
{\small\bibliographystyle{ieeenat_fullname}
\bibliography{main,paper/additional_references}}

\begin{thebibliography}{47}
\providecommand{\natexlab}[1]{#1}
\providecommand{\url}[1]{\texttt{#1}}
\expandafter\ifx\csname urlstyle\endcsname\relax
  \providecommand{\doi}[1]{doi: #1}\else
  \providecommand{\doi}{doi: \begingroup \urlstyle{rm}\Url}\fi

\bibitem[Arnab et~al.(2021)Arnab, Dehghani, Heigold, Sun, Lu{\v{c}}i{\'c}, and Schmid]{arnab2021vivit}
Anurag Arnab, Mostafa Dehghani, Georg Heigold, Chen Sun, Mario Lu{\v{c}}i{\'c}, and Cordelia Schmid.
\newblock {ViViT: A Video Vision Transformer}.
\newblock In \emph{Proceedings of the IEEE/CVF International Conference on Computer Vision (ICCV)}, pages 6836--6846, 2021.

\bibitem[Bardes et~al.(2024)Bardes, Garrido, Ponce, Chen, Rabbat, LeCun, Assran, and Ballas]{bardes2024vjepa}
Adrien Bardes, Quentin Garrido, Jean Ponce, Xinlei Chen, Michael Rabbat, Yann LeCun, Mahmoud Assran, and Nicolas Ballas.
\newblock {Revisiting Feature Prediction for Learning Visual Representations from Video}.
\newblock \emph{Transactions on Machine Learning Research}, 2024.

\bibitem[Bergner et~al.(2025)Bergner, Lippert, and Mahendran]{cropr}
Benjamin Bergner, Christoph Lippert, and Aravindh Mahendran.
\newblock {Token Cropr: Faster ViTs for Quite a Few Tasks}.
\newblock In \emph{Proceedings of the IEEE/CVF Conference on Computer Vision and Pattern Recognition (CVPR)}, pages 9740--9750, 2025.

\bibitem[Bertasius et~al.(2021)Bertasius, Wang, and Torresani]{bertasius2021timesformer}
Gedas Bertasius, Heng Wang, and Lorenzo Torresani.
\newblock {Is Space-Time Attention All You Need for Video Understanding?}
\newblock In \emph{International Conference on Machine Learning (ICML)}, pages 813--824. PMLR, 2021.

\bibitem[Bolya et~al.(2023)Bolya, Fu, Dai, Zhang, Feichtenhofer, and Hoffman]{tome}
Daniel Bolya, Cheng-Yang Fu, Xiaoliang Dai, Peizhao Zhang, Christoph Feichtenhofer, and Judy Hoffman.
\newblock {Token Merging: Your ViT But Faster}.
\newblock In \emph{International Conference on Learning Representations (ICLR)}, 2023.

\bibitem[Chen et~al.(2023{\natexlab{a}})Chen, Tong, Song, Wu, and Wang]{chen2023evad}
Lei Chen, Zhan Tong, Yibing Song, Gangshan Wu, and Limin Wang.
\newblock {Efficient Video Action Detection with Token Dropout and Context Refinement}.
\newblock In \emph{Proceedings of the IEEE/CVF International Conference on Computer Vision (ICCV)}, pages 10388--10399, 2023{\natexlab{a}}.

\bibitem[Chen et~al.(2023{\natexlab{b}})Chen, Shao, Xu, Lin, Zhang, Chao, Ji, Qiao, and Luo]{diffrate}
Mengzhao Chen, Wenqi Shao, Peng Xu, Mingbao Lin, Kaipeng Zhang, Fei Chao, Rongrong Ji, Yu Qiao, and Ping Luo.
\newblock {DiffRate: Differentiable Compression Rate for Efficient Vision Transformers}.
\newblock In \emph{Proceedings of the IEEE/CVF International Conference on Computer Vision (ICCV)}, pages 17164--17174, 2023{\natexlab{b}}.

\bibitem[Choi et~al.(2024)Choi, Lee, Chu, Choi, and Kim]{vidtldr}
Joonmyung Choi, Sanghyeok Lee, Jaewon Chu, Minhyuk Choi, and Hyunwoo~J. Kim.
\newblock {vid-TLDR: Training Free Token Merging for Light-weight Video Transformer}.
\newblock In \emph{Proceedings of the IEEE/CVF Conference on Computer Vision and Pattern Recognition (CVPR)}, pages 18771--18781, 2024.

\bibitem[Choudhury et~al.(2024)Choudhury, Zhu, Liu, Niinuma, Kitani, and Jeni]{rlt}
Rohan Choudhury, Guanglei Zhu, Sihan Liu, Koichiro Niinuma, Kris~M. Kitani, and L{\'a}szl{\'o}~A. Jeni.
\newblock {Don't Look Twice: Faster Video Transformers with Run-Length Tokenization}.
\newblock In \emph{Advances in Neural Information Processing Systems (NeurIPS)}, pages 28127--28149, 2024.

\bibitem[Dai et~al.(2017)Dai, Chang, Savva, Halber, Funkhouser, and Nie{\ss}ner]{scannet}
Angela Dai, Angel~X. Chang, Manolis Savva, Maciej Halber, Thomas Funkhouser, and Matthias Nie{\ss}ner.
\newblock {ScanNet: Richly-Annotated 3D Reconstructions of Indoor Scenes}.
\newblock In \emph{Proceedings of the IEEE Conference on Computer Vision and Pattern Recognition (CVPR)}, pages 5828--5839, 2017.

\bibitem[Dutson et~al.(2023)Dutson, Li, and Gupta]{eventful}
Matthew Dutson, Yin Li, and Mohit Gupta.
\newblock {Eventful Transformers: Leveraging Temporal Redundancy in Vision Transformers}.
\newblock In \emph{Proceedings of the IEEE/CVF International Conference on Computer Vision (ICCV)}, pages 16911--16923, 2023.

\bibitem[Fayyaz et~al.(2022)Fayyaz, Koohpayegani, Jafari, Sengupta, {Vaezi Joze}, Sommerlade, Pirsiavash, and Gall]{ats}
Mohsen Fayyaz, Soroush~Abbasi Koohpayegani, Farnoush~Rezaei Jafari, Sunando Sengupta, Hamid~Reza {Vaezi Joze}, Eric Sommerlade, Hamed Pirsiavash, and J{\"u}rgen Gall.
\newblock {Adaptive Token Sampling for Efficient Vision Transformers}.
\newblock In \emph{European Conference on Computer Vision (ECCV)}, pages 396--414. Springer, 2022.

\bibitem[Girdhar et~al.(2023)Girdhar, El-Nouby, Singh, Alwala, Joulin, and Misra]{omnimae}
Rohit Girdhar, Alaaeldin El-Nouby, Mannat Singh, Kalyan~Vasudev Alwala, Armand Joulin, and Ishan Misra.
\newblock {OmniMAE: Single Model Masked Pretraining on Images and Videos}.
\newblock In \emph{Proceedings of the IEEE/CVF Conference on Computer Vision and Pattern Recognition}, pages 10406--10417, 2023.

\bibitem[Goyal et~al.(2017)Goyal, Ebrahimi~Kahou, Michalski, Materzy{\'n}ska, Westphal, Kim, Haenel, Fruend, Yianilos, Mueller-Freitag, Hoppe, Thurau, Bax, and Memisevic]{something}
Raghav Goyal, Samira Ebrahimi~Kahou, Vincent Michalski, Joanna Materzy{\'n}ska, Susanne Westphal, Heuna Kim, Valentin Haenel, Ingo Fruend, Peter Yianilos, Moritz Mueller-Freitag, Florian Hoppe, Christian Thurau, Ingo Bax, and Roland Memisevic.
\newblock {The ``Something Something'' Video Database for Learning and Evaluating Visual Common Sense}.
\newblock In \emph{Proceedings of the IEEE International Conference on Computer Vision (ICCV)}, pages 5842--5850, 2017.

\bibitem[Hao et~al.(2025)Hao, Li, Gowda, Fisher, Huang, Arnab, and Sevilla-Lara]{hao2025lite}
Xinyue Hao, Gen Li, Shreyank~N Gowda, Robert~B. Fisher, Jonathan Huang, Anurag Arnab, and Laura Sevilla-Lara.
\newblock {Principles of Visual Tokens for Efficient Video Understanding}.
\newblock In \emph{Proceedings of the IEEE/CVF International Conference on Computer Vision}, pages 21254--21264, 2025.

\bibitem[Haurum et~al.(2023)Haurum, Escalera, Taylor, and Moeslund]{haurum2023whichtokens}
Joakim~Bruslund Haurum, Sergio Escalera, Graham~W. Taylor, and Thomas~B. Moeslund.
\newblock {Which Tokens to Use? Investigating Token Reduction in Vision Transformers}.
\newblock In \emph{Proceedings of the IEEE/CVF International Conference on Computer Vision Workshops}, pages 773--783, 2023.

\bibitem[Hwang et~al.(2024)Hwang, Yoon, Lee, and Hwang]{everest}
Sunil Hwang, Jaehong Yoon, Youngwan Lee, and Sung~Ju Hwang.
\newblock {EVEREST: Efficient Masked Video Autoencoder by Removing Redundant Spatiotemporal Tokens}.
\newblock In \emph{International Conference on Machine Learning (ICML)}, pages 20889--20907. PMLR, 2024.

\bibitem[Kim et~al.(2024)Kim, Gao, Hsu, Shen, and Jin]{kim2024tofu}
Minchul Kim, Shangqian Gao, Yen-Chang Hsu, Yilin Shen, and Hongxia Jin.
\newblock {Token Fusion: Bridging the Gap between Token Pruning and Token Merging}.
\newblock In \emph{Proceedings of the IEEE/CVF Winter Conference on Applications of Computer Vision (WACV)}, pages 1383--1392, 2024.

\bibitem[Koner et~al.(2024)Koner, Jain, Jain, Tresp, and Paul]{koner2024lookupvit}
Rajat Koner, Gagan Jain, Prateek Jain, Volker Tresp, and Sujoy Paul.
\newblock {LookupViT: Compressing Visual Information to a Limited Number of Tokens}.
\newblock In \emph{European Conference on Computer Vision}, pages 322--337. Springer, 2024.

\bibitem[Li et~al.(2023)Li, Wang, Li, Wang, He, Wang, and Qiao]{umt}
Kunchang Li, Yali Wang, Yizhuo Li, Yi Wang, Yinan He, Limin Wang, and Yu Qiao.
\newblock {Unmasked Teacher: Towards Training-Efficient Video Foundation Models}.
\newblock In \emph{Proceedings of the IEEE/CVF International Conference on Computer Vision}, pages 19948--19960, 2023.

\bibitem[Liang et~al.(2022)Liang, Ge, Tong, Song, Wang, and Xie]{liang2022evit}
Youwei Liang, Chongjian Ge, Zhan Tong, Yibing Song, Jue Wang, and Pengtao Xie.
\newblock {Not All Patches are What You Need: Expediting Vision Transformers via Token Reorganizations}.
\newblock In \emph{International Conference on Learning Representations (ICLR)}, 2022.

\bibitem[Liu et~al.(2024)Liu, Gehrig, Messikommer, Cannici, and Scaramuzza]{svit}
Yifei Liu, Mathias Gehrig, Nico Messikommer, Marco Cannici, and Davide Scaramuzza.
\newblock {Revisiting Token Pruning for Object Detection and Instance Segmentation}.
\newblock In \emph{Proceedings of the IEEE/CVF Winter Conference on Applications of Computer Vision (WACV)}, pages 2658--2668, 2024.

\bibitem[Oquab et~al.(2024)Oquab, Darcet, Moutakanni, Vo, Szafraniec, Khalidov, Fernandez, Haziza, Massa, El-Nouby, Assran, Ballas, Galuba, Howes, Huang, Li, Misra, Rabbat, Sharma, Synnaeve, Xu, J{\'e}gou, Mairal, Labatut, Joulin, and Bojanowski]{oquab2024dinov2}
Maxime Oquab, Timoth{\'e}e Darcet, Th{\'e}o Moutakanni, Huy~V. Vo, Marc Szafraniec, Vasil Khalidov, Pierre Fernandez, Daniel Haziza, Francisco Massa, Alaaeldin El-Nouby, Mahmoud Assran, Nicolas Ballas, Wojciech Galuba, Russell Howes, Po-Yao Huang, Shang-Wen Li, Ishan Misra, Michael Rabbat, Vasu Sharma, Gabriel Synnaeve, Hu Xu, Herv{\'e} J{\'e}gou, Julien Mairal, Patrick Labatut, Armand Joulin, and Piotr Bojanowski.
\newblock {DINOv2}: Learning robust visual features without supervision.
\newblock \emph{Transactions on Machine Learning Research}, 2024.

\bibitem[Pollard and Wray(2025)]{pollard2025videomerge}
Sam Pollard and Michael Wray.
\newblock {Video, How Do Your Tokens Merge?}
\newblock In \emph{Proceedings of the IEEE/CVF Conference on Computer Vision and Pattern Recognition Workshops}, pages 3347--3356, 2025.

\bibitem[Pont-Tuset et~al.(2017)Pont-Tuset, Perazzi, Caelles, Arbel{\'a}ez, Sorkine-Hornung, and Van~Gool]{davis2017}
Jordi Pont-Tuset, Federico Perazzi, Sergi Caelles, Pablo Arbel{\'a}ez, Alexander Sorkine-Hornung, and Luc Van~Gool.
\newblock {The 2017 DAVIS Challenge on Video Object Segmentation}.
\newblock \emph{arXiv preprint arXiv:1704.00675}, 2017.

\bibitem[Qing et~al.(2024)Qing, Zhang, Huang, Wang, Wang, Lv, Gao, and Sang]{qing2024mar}
Zhiwu Qing, Shiwei Zhang, Ziyuan Huang, Xiang Wang, Yuehuan Wang, Yiliang Lv, Changxin Gao, and Nong Sang.
\newblock {MAR: Masked Autoencoders for Efficient Action Recognition}.
\newblock \emph{IEEE Transactions on Multimedia}, 26:\penalty0 218--233, 2024.

\bibitem[Rao et~al.(2021)Rao, Zhao, Liu, Lu, Zhou, and Hsieh]{rao2021dynamicvit}
Yongming Rao, Wenliang Zhao, Benlin Liu, Jiwen Lu, Jie Zhou, and Cho-Jui Hsieh.
\newblock {DynamicViT: Efficient Vision Transformers with Dynamic Token Sparsification}.
\newblock In \emph{Advances in Neural Information Processing Systems (NeurIPS)}, pages 13937--13949, 2021.

\bibitem[Ryoo et~al.(2021)Ryoo, Piergiovanni, Arnab, Dehghani, and Angelova]{tokenlearner}
Michael Ryoo, AJ Piergiovanni, Anurag Arnab, Mostafa Dehghani, and Anelia Angelova.
\newblock {TokenLearner: Adaptive Space-Time Tokenization for Videos}.
\newblock In \emph{Advances in Neural Information Processing Systems (NeurIPS)}, pages 12786--12797, 2021.

\bibitem[Salehi et~al.(2024)Salehi, Dorkenwald, Thoker, Gavves, Snoek, and Asano]{salehi2024sigma}
Mohammadreza Salehi, Michael Dorkenwald, Fida~Mohammad Thoker, Efstratios Gavves, Cees G.~M. Snoek, and Yuki~M. Asano.
\newblock {SIGMA: Sinkhorn-Guided Masked Video Modeling}.
\newblock In \emph{European Conference on Computer Vision (ECCV)}, pages 293--312. Springer, 2024.

\bibitem[Sarkar et~al.(2025)Sarkar, Datta, Kundu, Zheng, Bhattacharyya, and Beerel]{maskvd}
Sreetama Sarkar, Gourav Datta, Souvik Kundu, Kai Zheng, Chirayata Bhattacharyya, and Peter~A. Beerel.
\newblock {MaskVD: Region Masking for Efficient Video Object Detection}.
\newblock In \emph{Proceedings of the IEEE/CVF Winter Conference on Applications of Computer Vision (WACV)}, pages 1955--1964, 2025.

\bibitem[Shen et~al.(2025)Shen, Hao, He, Zhao, Zhang, Liu, Bao, and Ding]{tempme}
Leqi Shen, Tianxiang Hao, Tao He, Sicheng Zhao, Yifeng Zhang, Pengzhang Liu, Yongjun Bao, and Guiguang Ding.
\newblock {TempMe: Video Temporal Token Merging for Efficient Text-Video Retrieval}.
\newblock In \emph{International Conference on Learning Representations (ICLR)}, 2025.

\bibitem[Soldan et~al.(2025)Soldan, Caba~Heilbron, Ghanem, Sivic, and Russell]{residualvit}
Mattia Soldan, Fabian Caba~Heilbron, Bernard Ghanem, Josef Sivic, and Bryan Russell.
\newblock {ResidualViT for Efficient Temporally Dense Video Encoding}.
\newblock In \emph{Proceedings of the IEEE/CVF International Conference on Computer Vision (ICCV)}, pages 22305--22315, 2025.

\bibitem[Sun et~al.(2020)Sun, Kretzschmar, Dotiwalla, Chouard, Patnaik, Tsui, Guo, Zhou, Chai, Caine, Vasudevan, Han, Ngiam, Zhao, Timofeev, Ettinger, Krivokon, Gao, Joshi, Zhang, Shlens, Chen, and Anguelov]{waymo}
Pei Sun, Henrik Kretzschmar, Xerxes Dotiwalla, Aurelien Chouard, Vijaysai Patnaik, Paul Tsui, James Guo, Yin Zhou, Yuning Chai, Benjamin Caine, Vijay Vasudevan, Wei Han, Jiquan Ngiam, Hang Zhao, Aleksei Timofeev, Scott Ettinger, Maxim Krivokon, Amy Gao, Aditya Joshi, Yu Zhang, Jonathon Shlens, Zhifeng Chen, and Dragomir Anguelov.
\newblock {Scalability in Perception for Autonomous Driving: Waymo Open Dataset}.
\newblock In \emph{Proceedings of the IEEE/CVF Conference on Computer Vision and Pattern Recognition (CVPR)}, pages 2446--2454, 2020.

\bibitem[Tang et~al.(2022)Tang, Han, Wang, Xu, Guo, Xu, and Tao]{patchslimming}
Yehui Tang, Kai Han, Yunhe Wang, Chang Xu, Jianyuan Guo, Chao Xu, and Dacheng Tao.
\newblock {Patch Slimming for Efficient Vision Transformers}.
\newblock In \emph{Proceedings of the IEEE/CVF Conference on Computer Vision and Pattern Recognition (CVPR)}, pages 12165--12174, 2022.

\bibitem[Tong et~al.(2022)Tong, Song, Wang, and Wang]{tong2022videomae}
Zhan Tong, Yibing Song, Jue Wang, and Limin Wang.
\newblock {VideoMAE: Masked Autoencoders are Data-Efficient Learners for Self-Supervised Video Pre-Training}.
\newblock In \emph{Advances in Neural Information Processing Systems (NeurIPS)}, pages 10078--10093, 2022.

\bibitem[Wang et~al.(2022{\natexlab{a}})Wang, Yang, Li, Liu, Wu, and Jiang]{wang2022stts}
Junke Wang, Xitong Yang, Hengduo Li, Li Liu, Zuxuan Wu, and Yu-Gang Jiang.
\newblock {Efficient Video Transformers with Spatial-Temporal Token Selection}.
\newblock In \emph{European Conference on Computer Vision (ECCV)}, pages 69--86. Springer, 2022{\natexlab{a}}.

\bibitem[Wang et~al.(2023)Wang, Huang, Zhao, Tong, He, Wang, Wang, and Qiao]{wang2023videomaev2}
Limin Wang, Bingkun Huang, Zhiyu Zhao, Zhan Tong, Yinan He, Yi Wang, Yali Wang, and Yu Qiao.
\newblock {VideoMAE V2: Scaling Video Masked Autoencoders with Dual Masking}.
\newblock In \emph{Proceedings of the IEEE/CVF Conference on Computer Vision and Pattern Recognition (CVPR)}, pages 14549--14560, 2023.

\bibitem[Wang et~al.(2022{\natexlab{b}})Wang, Chen, Wu, Chen, Dai, Liu, Jiang, Zhou, and Yuan]{bevt}
Rui Wang, Dongdong Chen, Zuxuan Wu, Yinpeng Chen, Xiyang Dai, Mengchen Liu, Yu-Gang Jiang, Luowei Zhou, and Lu Yuan.
\newblock {BEVT: BERT Pretraining of Video Transformers}.
\newblock In \emph{Proceedings of the IEEE/CVF Conference on Computer Vision and Pattern Recognition}, pages 14733--14743, 2022{\natexlab{b}}.

\bibitem[Wang et~al.(2024)Wang, Li, Li, Yu, He, Chen, Pei, Zheng, Xu, Wang, Shi, Jiang, Li, Zhang, Huang, Qiao, Wang, and Wang]{wang2024internvideo2}
Yi Wang, Kunchang Li, Xinhao Li, Jiashuo Yu, Yinan He, Guo Chen, Baoqi Pei, Rongkun Zheng, Jilan Xu, Zun Wang, Yansong Shi, Tianxiang Jiang, SongZe Li, Hongjie Zhang, Yifei Huang, Yu Qiao, Yali Wang, and Limin Wang.
\newblock {InternVideo2: Scaling Foundation Models for Multimodal Video Understanding}.
\newblock In \emph{European Conference on Computer Vision (ECCV)}, pages 396--416. Springer, 2024.

\bibitem[Wei et~al.(2022)Wei, Fan, Xie, Wu, Yuille, and Feichtenhofer]{maskfeat}
Chen Wei, Haoqi Fan, Saining Xie, Chao-Yuan Wu, Alan Yuille, and Christoph Feichtenhofer.
\newblock {Masked Feature Prediction for Self-Supervised Visual Pre-Training}.
\newblock In \emph{Proceedings of the IEEE/CVF Conference on Computer Vision and Pattern Recognition (CVPR)}, pages 14668--14678, 2022.

\bibitem[Xu et~al.(2022)Xu, Zhang, Zhang, Sheng, Li, Dong, Zhang, Xu, and Sun]{xu2022evovit}
Yifan Xu, Zhijie Zhang, Mengdan Zhang, Kekai Sheng, Ke Li, Weiming Dong, Liqing Zhang, Changsheng Xu, and Xing Sun.
\newblock {Evo-ViT: Slow-Fast Token Evolution for Dynamic Vision Transformer}.
\newblock \emph{Proceedings of the AAAI Conference on Artificial Intelligence}, 36\penalty0 (3):\penalty0 2964--2972, 2022.

\bibitem[Yin et~al.(2022)Yin, Vahdat, Alvarez, Mallya, Kautz, and Molchanov]{yin2022avit}
Hongxu Yin, Arash Vahdat, Jose~M. Alvarez, Arun Mallya, Jan Kautz, and Pavlo Molchanov.
\newblock {A-ViT: Adaptive Tokens for Efficient Vision Transformer}.
\newblock In \emph{Proceedings of the IEEE/CVF Conference on Computer Vision and Pattern Recognition (CVPR)}, pages 10809--10818, 2022.

\bibitem[Yung et~al.(2025)Yung, Bragman, Xu, Luengo, Stoyanov, and Mazomenos]{yung2025tca}
Ka-Wai Yung, Felix J.~S. Bragman, Jialang Xu, Imanol Luengo, Danail Stoyanov, and Evangelos~B. Mazomenos.
\newblock {Temporal Cluster Assignment for Efficient Real-Time Video Segmentation}.
\newblock \emph{arXiv preprint arXiv:2508.05851}, 2025.

\bibitem[Zhao et~al.(2024)Zhao, Gundavarapu, Yuan, Zhou, Yan, Sun, Friedman, Qian, Weyand, Zhao, Hornung, Schroff, Yang, Ross, Wang, Adam, Sirotenko, Liu, and Gong]{videoprism}
Long Zhao, Nitesh~Bharadwaj Gundavarapu, Liangzhe Yuan, Hao Zhou, Shen Yan, Jennifer~J. Sun, Luke Friedman, Rui Qian, Tobias Weyand, Yue Zhao, Rachel Hornung, Florian Schroff, Ming-Hsuan Yang, David~A. Ross, Huisheng Wang, Hartwig Adam, Mikhail Sirotenko, Ting Liu, and Boqing Gong.
\newblock {VideoPrism: A Foundational Visual Encoder for Video Understanding}.
\newblock In \emph{Proceedings of the 41st International Conference on Machine Learning}, pages 60785--60811. PMLR, 2024.

\bibitem[Zhou et~al.(2023)Zhou, Liu, Bae, He, Samaras, and Prasanna]{zhou2023tokensparsification}
Lei Zhou, Huidong Liu, Joseph Bae, Junjun He, Dimitris Samaras, and Prateek Prasanna.
\newblock {Token Sparsification for Faster Medical Image Segmentation}.
\newblock In \emph{Information Processing in Medical Imaging (IPMI)}, pages 743--754. Springer, 2023.

\bibitem[Zhu et~al.(2017)Zhu, Xiong, Dai, Yuan, and Wei]{zhu2017dff}
Xizhou Zhu, Yuwen Xiong, Jifeng Dai, Lu Yuan, and Yichen Wei.
\newblock {Deep Feature Flow for Video Recognition}.
\newblock In \emph{Proceedings of the IEEE Conference on Computer Vision and Pattern Recognition (CVPR)}, pages 2349--2358, 2017.

\bibitem[Zoran et~al.(2026)Zoran, Parthasarathy, Yang, Hudson, Carreira, and Zisserman]{zoran2026rvm}
Daniel Zoran, Nikhil Parthasarathy, Yi Yang, Drew~A. Hudson, Jo{\~a}o Carreira, and Andrew Zisserman.
\newblock {Recurrent Video Masked Autoencoders}.
\newblock In \emph{Proceedings of the IEEE/CVF Conference on Computer Vision and Pattern Recognition (CVPR)}, pages 17744--17755, 2026.

\end{thebibliography}

\onecolumn
\begin{center}
\Large\bfseries Supplementary Material
\end{center}
\setlength{\intextsep}{8pt plus 2pt minus 2pt}

\appendix
\setcounter{table}{0}
\setcounter{figure}{0}
\renewcommand{\thetable}{S\arabic{table}}
\renewcommand{\thefigure}{S\arabic{figure}}
\renewcommand{\theHtable}{supp.\arabic{table}}
\renewcommand{\theHfigure}{supp.\arabic{figure}}
\renewcommand{\topfraction}{.95}
\renewcommand{\bottomfraction}{.9}
\renewcommand{\textfraction}{.05}
\renewcommand{\floatpagefraction}{.8}

\section{Implementation and Evaluation Details}
\label{sec:supp-implementation}
\subsection{Model architectures}
For each RVM configuration~\cite{zoran2026rvm}, we jointly pretrain its
ViT-B/16 frame encoder and recurrent module from scratch to predict features
from DINOv2 ViT-B~\cite{oquab2024dinov2}, then freeze both for downstream
evaluation. Each run uses 250 million samples drawn from 2.5 million
YouTube videos. The clip experiments use released, frozen ViT-L checkpoints
of VideoMAE-v1~\cite{tong2022videomae} and V-JEPA~\cite{bardes2024vjepa}.

\subsection{SDP in recurrent models}
The principal RVM configuration encodes the first frame in full. In each
later frame, 25\% of positions continue past block 2. The recurrent module
receives deep outputs at these positions and layer-normalized block-2
features elsewhere. The random control uses the same per-frame budget.
Uniformly shallow models stop at block $k$ for every position. SDP w/o shallow
features updates only selected positions in the recurrent module.

\subsection{SDP in frozen clip encoders}
A 16-frame clip has eight temporal slices of $2\times16\times16$ tubelets.
Each slice has $P=196$ positions at $224\times224$ and $P=1650$ at
$480\times880$. The retained embeddings keep their original coordinates,
and all 24 blocks process the compact sequence with non-causal attention.

For removal fraction $q$, the retained count is
$K=\max\{P,\min\{N,\lfloor(1-q)N+\tfrac12\rfloor\}\}$,
where $N=8P$.
\begin{quote}\small
\begin{tabular}{@{}l@{}}
1. Embed the clip and add positional information.\\
2. Score adjacent-slice cosine change at each spatial position.\\
3. Retain the initial slice and the $K-P$ highest-scoring later tokens.\\
4. Gather and jointly encode the $K$ retained tokens.\\
5. Return selected outputs or assemble the chosen feature grid.
\end{tabular}
\end{quote}
On both VideoMAE and V-JEPA, the feature-change and pixel-change selectors
use cosine distance at corresponding spatial positions in adjacent slices.
The feature-change selector compares embeddings, and the pixel-change
selector compares RGB tubelets. The random and pixel-change controls
both use temporal carry.

\subsection{Output representations}
For each frozen clip encoder, we hold the retained tokens and their deep
outputs fixed across constructions. Selected-only output preserves the
tokens' original coordinates. To complete a grid, we fill skipped positions
with zeros, calibrated current input embeddings, or the latest deep output
at the same coordinate. Carry resets at each clip boundary and uses no
motion compensation. Completion precedes readout preprocessing. For
supervised tasks, we train a separate head on each input format using the
same recipe within each readout architecture.

\subsection{Readout head architectures}
Table~\ref{tab:supp-readouts} lists the supported inputs for each task.
For batch size $B$ and frozen encoder width $D=1024$, the attention
input has shape $B\times M\times D$, where $M=K$ for selected-only
output and $M=N$ for a completed grid. For the latter, we flatten the
temporal and spatial axes of the $B\times T\times H_p\times W_p\times D$ grid.

\begin{table}[H]\centering\footnotesize\setlength{\tabcolsep}{4pt}
\begin{tabular}{@{}>{\raggedright\arraybackslash}p{2.9cm}>{\raggedright\arraybackslash}p{3.2cm}>{\raggedright\arraybackslash}p{6.0cm}>{\raggedright\arraybackslash}p{2.1cm}@{}}
\toprule
Interface & Input & Prediction mechanism & Output\\
\midrule
Attention recognition & Selected or completed features & Single learned query;
12-head cross-attention pooling at width 768, followed by a 174-class projection & Video class\\
Attention depth & Selected or completed features & Spatial prediction queries
attend to the feature sequence and decode depth patches & Depth map\\
Pooled linear recognition & Selected or completed features & Mean over all
supplied vectors, including substitutes, followed by a 174-class linear classifier & Video class\\
Linear depth & Full feature grid & Prediction at grid positions followed by
spatial resizing; no cross-attention to retained tokens & Depth map\\
Attention tracking & Selected or completed features & Initial-box Fourier
embeddings and an MLP form queries that attend to video features & Boxes over time\\
DAVIS propagation & Spatial feature grids & Similarity-weighted nearest-neighbor
mask propagation & Segmentation masks\\
\bottomrule
\end{tabular}
\caption{Downstream interfaces. Selected-only output is compatible with the
set-based readout heads; grid-based linear depth and DAVIS propagation require
a spatial feature grid.}
\label{tab:supp-readouts}
\end{table}

Attention readout heads normalize features along the channel axis before
key/value projection. The attention depth head has width 1,024 and
16 heads, and decodes $2\times8\times8$ values per prediction patch.
For frame-level outputs, we interpolate the eight temporal slices to
16 frames within each encoder chunk before concatenating chunks.

\paragraph{Shallow calibration.}
At frozen $k=0$, $S$ denotes the input embeddings. For each channel, we
compute their moments across the batch, time, and spatial axes, and those of
the normalized deep features $Z$ across the batch and retained sequence:
\[
\bar S_{i,d}=\frac{S_{i,d}-\mu_{S,d}}{\sigma_{S,d}+\epsilon}
(\sigma_{Z,d}+\epsilon)+\mu_{Z,d},\qquad \epsilon=10^{-6}.
\]
Calibration statistics are recomputed during each evaluation forward pass,
so substitutes can depend on other examples sharing that pass.
Calibration adds no trainable parameters.

\subsection{Training and task evaluation}
We follow RVM's frozen-backbone evaluation framework~\cite{zoran2026rvm}.
In our experiments, we train task readout heads for 40,000 steps.
Table~\ref{tab:supp-training} specifies the optimization recipe.
For SSv2, we train attention and pooled linear readout heads with summed
cross-entropy losses; attention depth uses masked L2 loss. The attention and linear
branches have separate readout head parameters. Adapted readout heads are
trained from random initialization on each representation; unchanged
dense-trained readout heads receive no further optimization.

\begin{table}[H]\centering\footnotesize
\begin{tabular}{@{}llll@{}}
\toprule
Setting & SSv2 & ScanNet & Waymo\\
\midrule
Optimizer & AdamW & AdamW & AdamW\\
Peak learning rate & $3\times10^{-4}$ & $3\times10^{-4}$ & $5\times10^{-4}$\\
Final learning rate & $10^{-7}$ & $10^{-7}$ & $10^{-7}$\\
Schedule & Linear warm-up, cosine decay & Same & Same\\
Warm-up & 1,000 steps & 1,000 steps & 1,000 steps\\
Weight decay & $10^{-4}$ & $10^{-4}$ & $10^{-4}$\\
Global batch size & 32 & 32 & 32\\
Training duration & 40,000 steps & 40,000 steps & 40,000 steps\\
Encoder & Frozen & Frozen & Frozen\\
\bottomrule
\end{tabular}
\caption{Optimization settings for readout heads trained with frozen encoders. Warm-up starts
at zero learning rate; cosine decay occupies the remaining 39,000 steps.
The RVM frame encoder and recurrent module are pretrained before this readout stage.}
\label{tab:supp-training}
\end{table}

For \href{https://www.qualcomm.com/developer/software/something-something-v-2-dataset}{SSv2}~\cite{something},
we shuffle training clips, apply color jitter,
and report top-1 accuracy on 24,777 validation videos. For
ScanNet~\cite{scannet}, we report unscaled AbsRel at pixels with valid depth
in the validation split. Waymo~\cite{waymo} tracking is conditioned on the initial box and
uses non-causal clip features. Final mean 2D box IoU uses 5,000 batches of
32 validation clips.

DAVIS-2017~\cite{davis2017} propagation uses normalized spatial features,
seven nearest neighbors, and a softmax temperature of 0.7. We average region
similarity $\mathcal J$ and contour accuracy $\mathcal F$ over the 30 full
validation sequences. Each sequence uses only its initial mask, including
sequences that span several encoder chunks. Repeated
DAVIS evaluations vary the random token mask. Repeated supervised evaluations
vary readout training. We report the run count, mean, and sample standard
deviation for repeated configurations. Differences are calculated before rounding source scores.

\section{Computational Accounting}
\label{sec:supp-cost}
For frozen encoders, we model embedding and transformer FLOPs per clip.
For RVM, we report approximate model FLOPs per sequence. Each comparison
uses the cost measure for its model setting.

\subsection{Frozen-encoder FLOPs}
We count a multiply-add as two operations. For feature width $D$ and MLP
width $4D$, the leading cost of a block with $n$ tokens is
\[
c(n)=24nD^2+4n^2D.
\]
The first term accounts for attention projections and the MLP; the second
accounts for attention interactions. Full-grid tubelet embedding costs
$C_{\mathrm{embed}}=2N(2\cdot16^2\cdot3)D$.
Selecting $K$ tokens after $k$ of the $L$ blocks gives
\[
C_{\mathrm{enc}}(k,K)=C_{\mathrm{embed}}+k\,c(N)+(L-k)c(K).
\]
Selection, output construction, normalization, and task readout heads are
excluded. With $D=1024$, $L=24$, and $k=0$, the counts are:
\begin{table}[H]
\centering\footnotesize\begin{tabular}{@{}lrrrr@{}}
\toprule
Removal & $K_{224}$ & GFLOPs$_{224}$ & $K_{\rm DAVIS}$ & GFLOPs$_{\rm DAVIS}$\\
\midrule
0\% & 1568 & 1193.7 & 13200 & 25142.5\\
25\% & 1176 & 851.2 & 9900 & 15655.7\\
50\% & 784 & 538.9 & 6600 & 8309.9\\
67.5\% & 510 & 338.5 & 4290 & 4441.8\\
75\% & 392 & 256.8 & 3300 & 3105.2\\
87.5\% & 196 & 127.1 & 1650 & 1305.7\\
\bottomrule\end{tabular}
\caption{Frozen-encoder token counts and modeled encoder GFLOPs per clip or encoder chunk.
The initial slice is retained in full; 87.5\% removal is the anchor-only endpoint.}
\label{tab:supp-encoder-costs}
\end{table}

Parameter storage is unchanged by reducing the input sequence.

\subsection{ToMe computation}
ToMe~\cite{tome} progressively merges tokens inside transformer blocks.
Let $n_\ell$ be the sequence entering attention and $n'_\ell$ the sequence
after merging in block $\ell$. Attention is computed before merging and
the MLP afterward, giving
\[
C_{\mathrm{ToMe}}=C_{\mathrm{embed}}+
\sum_{\ell=1}^{L}\bigl(8n_\ell D^2+4n_\ell^2D+16n'_\ell D^2\bigr).
\]
This is the convention used for the plotted ToMe costs.
Unmerging maps features back to their spatial positions for readout heads;
it does not rerun the encoder on the full sequence. The merging schedule depends
on input resolution; its rate parameter differs from SDP's removal fraction.
At $224\times224$, 50\%-removal SDP gathers 784 tokens before block 1,
whereas ToMe $r=64$ starts with 1,568 and finishes with 56 before
unmerging. The comparison uses similar FLOPs,
with different token counts and reduction schedules.
\begin{table}[H]
\centering\footnotesize\begin{tabular}{@{}lrrrr@{}}
\toprule
Rate label & Final $K_{224}$ & GFLOPs$_{224}$ & Final $K_{\rm DAVIS}$ & GFLOPs$_{\rm DAVIS}$\\
\midrule
16 & 1184 & 1023.9 & 9888 & 20347.1\\
32 & 800 & 863.2 & 6600 & 16253.7\\
48 & 416 & 711.6 & 3312 & 12825.2\\
64 & 56 & 569.4 & 720 & 10591.0\\
\bottomrule\end{tabular}
\caption{ToMe merge targets and modeled encoder GFLOPs.
The labels 16, 32, 48, and 64 give the target merges per block at
$224\times224$. At the DAVIS resolution ($480\times880$), the cost profiles
record corresponding targets of 138, 275, 412, and 520. Final token counts
are reported before unmerging.}
\label{tab:supp-tome-costs}
\end{table}

\subsection{RVM computation}
The dense reference is 68.63 GFLOPs per sequence. Reduced counts are obtained by dividing
this reference by the reported dense-to-reduced computation ratio. Since
these ratios are rounded, reconstructed counts are approximate.
The principal SDP with shallow features configuration has a ratio of 1.66, corresponding
to 41.34 GFLOPs and a 39.8\% reduction.

\section{Additional Results for Frozen Encoders}
\label{sec:supp-frozen}
\subsection{Feature construction across budgets}
\begin{figure}[!htbp]\centering
\includegraphics[width=\textwidth]{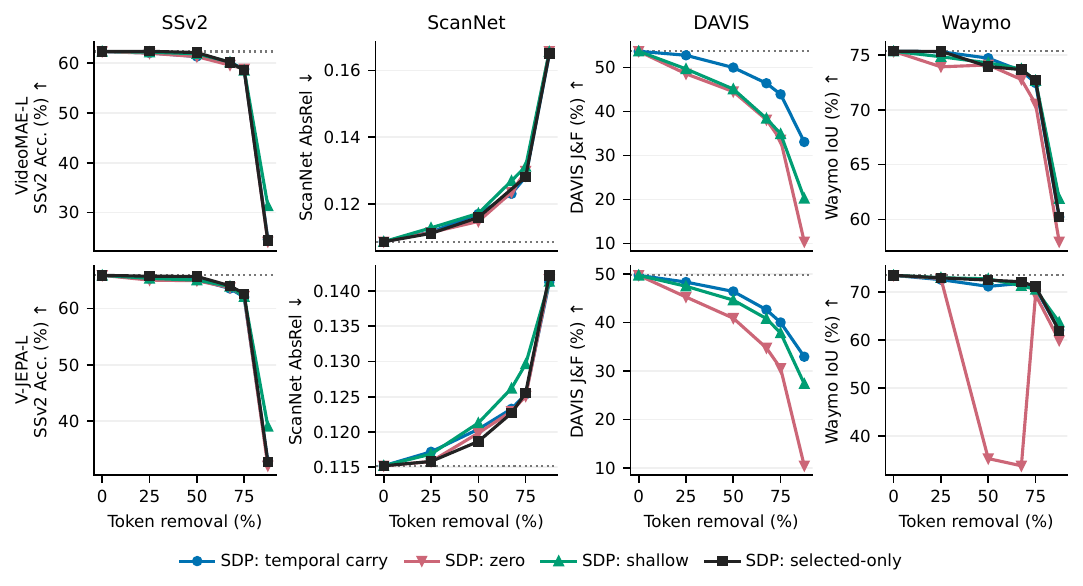}
\caption{\textbf{Feature construction across token-removal budgets.}
The curves include the initial-slice-only endpoint. Points are individual
final evaluations; selected-only output is unsupported for DAVIS.
Section~\ref{sec:supp-repetitions} reports tracking variability.}
\label{fig:supp-output-curves}
\end{figure}

Figure~\ref{fig:supp-output-curves} extends the main comparison to zero and
shallow completion across removal budgets. Supervised results use attention
readout heads trained on each representation. At the 87.5\% endpoint, only
the initial slice receives deep encoding. Supplying current input embeddings
raises recognition accuracy from 24.35\% to 31.34\% on VideoMAE and from
32.79\% to 39.10\% on V-JEPA relative to selected-only output. Thus, their
limited benefit for depth at 75\% removal does not extend to every task and budget.

\subsection{Depth at 50\% removal}
Table~\ref{tab:supp-depth-repeated} complements the 75\% results in main
Table~2. Carry and zero give similar attention-depth errors, while carry
substantially improves grid-based linear depth. Calibrated input embeddings
give higher mean error than zeros in both pipelines.
\begin{table}[H]\centering\footnotesize
\campaignfit{\begin{tabular}{@{}llrrrr@{}}
\toprule
Backbone & Head & Carry & Zero & Shallow & Selected-only\\
\midrule
VideoMAE-L & Attention & $0.1171\pm0.0005$ (3) & $0.1158\pm0.0010$ (3) & $0.1179\pm0.0006$ (3) & $0.1159$ (1)\\
VideoMAE-L & Linear & $0.1516\pm0.0001$ (3) & $0.2062\pm0.0001$ (3) & $0.2228\pm0.0001$ (3) & \textsc{n/a}\\
V-JEPA-L & Attention & $0.1203\pm0.0001$ (3) & $0.1196\pm0.0003$ (3) & $0.1220\pm0.0010$ (3) & $0.1187$ (1)\\
V-JEPA-L & Linear & $0.1797\pm0.0002$ (3) & $0.2342\pm0.0002$ (3) & $0.2488\pm0.0001$ (3) & \textsc{n/a}\\
\bottomrule
\end{tabular}}
\caption{ScanNet AbsRel at 50\% removal. Mean $\pm$ sample SD with run count
in parentheses; selected-only scores are individual evaluations.
N/A denotes an unsupported input.}
\label{tab:supp-depth-repeated}
\end{table}

Repeated means and the individual evaluations in the curves summarize
different sets of runs and need not coincide.

\subsection{Readout head training variability}
\label{sec:supp-repetitions}
Table~\ref{tab:supp-training-variability} retains the recognition and tracking
repetitions that complement the main depth and selection comparisons.
V-JEPA tracking with zero completion varies substantially across runs:
IoU is $59.41\pm20.92$ at 50\% removal and $57.46\pm21.23$ at 75\%.
Individual failures should therefore not be treated as stable performance
estimates or evidence of a particular failure mechanism.
\begin{table}[H]\centering\footnotesize
\campaignfit{\begin{tabular}{@{}llrrrr@{}}
\toprule
Removal & Construction / selector & \multicolumn{2}{c}{VideoMAE-L} & \multicolumn{2}{c}{V-JEPA-L}\\
 & & SSv2 (\%) & Waymo IoU (\%) & SSv2 (\%) & Waymo IoU (\%)\\
\midrule
50\% & Temporal carry & $61.35\pm 0.03$ & $74.46\pm 0.39$ & $64.86\pm 0.27$ & $72.23\pm 1.09$\\
50\% & Zero & $61.28\pm 0.19$ & $73.84\pm 0.38$ & $64.87\pm 0.14$ & $59.41\pm 20.92$\\
50\% & Shallow & $61.60\pm 0.29$ & $74.01\pm 0.29$ & $65.08\pm 0.15$ & $72.62\pm 0.07$\\
50\% & Random & $61.12\pm 0.34$ & $74.26\pm 0.08$ & $64.89\pm 0.22$ & $72.26\pm 0.15$\\
75\% & Temporal carry & $58.41\pm 0.37$ & $72.60\pm 0.16$ & $62.01\pm 0.02$ & $70.58\pm 0.31$\\
75\% & Zero & $58.42\pm 0.64$ & $70.89\pm 0.87$ & $62.40\pm 0.16$ & $57.46\pm 21.23$\\
75\% & Shallow & $58.31\pm 0.27$ & $72.28\pm 0.34$ & $62.40\pm 0.27$ & $69.94\pm 0.49$\\
75\% & Random & $58.33\pm 0.22$ & $72.37\pm 0.24$ & $62.10\pm 0.33$ & $70.08\pm 0.18$\\
\bottomrule
\end{tabular}}
\caption{Recognition and tracking across three independently trained readout
heads. All entries are mean $\pm$ sample SD from final evaluations.
Random selection uses temporal carry.}
\label{tab:supp-training-variability}
\end{table}

\subsection{Selection across budgets}
Table~\ref{tab:supp-selection-50} complements the 75\% comparison in main
Table~3. Repeated depth evaluations favor random over feature-change selection
on both backbones, whereas change-based selection gives higher DAVIS scores.
\begin{table}[H]\centering\footnotesize
\campaignfit{\begin{tabular}{@{}llrrrr@{}}
\toprule
Backbone & Selector & SSv2 (\%) & AbsRel & Waymo IoU (\%) & DAVIS (\%)\\
\midrule
VideoMAE-L & Feature change & $61.35\pm 0.03$ (3) & $0.1171\pm 0.0005$ (3) & $74.46\pm 0.39$ (3) & $49.97$ (1)\\
VideoMAE-L & Random & $61.12\pm 0.34$ (3) & $0.1151\pm 0.0003$ (3) & $74.26\pm 0.08$ (3) & $45.03\pm 0.27$ (3)\\
VideoMAE-L & Pixel change & $61.57$ (1) & $0.1162$ (1) & $74.81$ (1) & $50.46$ (1)\\
V-JEPA-L & Feature change & $64.86\pm 0.27$ (3) & $0.1203\pm 0.0001$ (3) & $72.23\pm 1.09$ (3) & $46.42$ (1)\\
V-JEPA-L & Random & $64.89\pm 0.22$ (3) & $0.1180\pm 0.0007$ (3) & $72.26\pm 0.15$ (3) & $44.24\pm 0.24$ (3)\\
V-JEPA-L & Pixel change & $64.68$ (1) & $0.1200$ (1) & $72.10$ (1) & $46.71$ (1)\\
\bottomrule
\end{tabular}}
\caption{Selection at 50\% removal. Parentheses give run counts. Repeated
results report mean $\pm$ sample SD. All selectors use temporal carry.}
\label{tab:supp-selection-50}
\end{table}

Table~\ref{tab:supp-selection-75-repeated} gives the repetitions for main
Table~3. SSv2 and ScanNet vary readout initialization, while random
DAVIS varies the token mask.
\begin{table}[H]\centering\footnotesize
\campaignfit{\begin{tabular}{@{}llrrr@{}}
\toprule
Backbone & Selection & SSv2 Acc. (\%) $\uparrow$ & ScanNet AbsRel $\downarrow$ & DAVIS J\&F (\%) $\uparrow$\\
\midrule
VideoMAE-L & Random & $58.33\pm0.22$ & $0.1244\pm0.0005$ & $38.65\pm0.17$\\
VideoMAE-L & Feature change & $58.41\pm0.37$ & $0.1287\pm0.0006$ & 43.89\\
\midrule
V-JEPA-L & Random & $62.10\pm0.33$ & $0.1241\pm0.0008$ & $38.14\pm0.31$\\
V-JEPA-L & Feature change & $62.01\pm0.02$ & $0.1261\pm0.0006$ & 40.01\\
\bottomrule
\end{tabular}}
\caption{Selection at 75\% removal with temporal carry. Entries with $\pm$
give the mean and sample SD over three runs; other entries are individual
evaluations.}
\label{tab:supp-selection-75-repeated}
\end{table}

\section{Readout Head Adaptation and Compatibility}
\label{sec:supp-transfer}
\noindent\textbf{Protocol.}
The recognition and depth comparisons in main Section 4.5 reuse dense-trained
readout heads saved at 40,000 steps. Adapted heads are independently trained
from random initialization for 40,000 steps on features constructed as at
evaluation. Each unchanged/adapted pair receives identical frozen-encoder
features; only the readout head weights differ.

\noindent\textbf{Supporting depth results.}
V-JEPA reproduces the VideoMAE pattern reported in the main text. At 75\%
removal, attention-depth AbsRel with carry and zeros is 0.1887 and 0.4738
using unchanged heads, versus 0.1253 and 0.1251 after training on reduced
features. For grid-based linear heads, the corresponding errors are 0.2367
and 0.2969 before adaptation, and 0.1847 and 0.2937 afterward. Thus, carry
retains a substantial advantage for linear depth after training.
At 50\% removal, the adapted attention carry--zero gaps are also small
(at most 0.0022 AbsRel), while carry lowers adapted linear error by 0.0545
on VideoMAE and 0.0546 on V-JEPA. These are individual evaluations;
Table~\ref{tab:supp-depth-repeated} and main Table~2 report repeated
adapted-head results.

\noindent\textbf{Scope.}
Adaptation does not improve every readout configuration. V-JEPA pooled
linear recognition with zero completion at 75\% removal scores 41.86\%
with unchanged weights and 38.99\% with a newly trained head.

\end{document}